\documentclass[english,a4paper,12pt]{article}
\usepackage[T1]{fontenc}
\usepackage{lmodern}
\usepackage{amsmath,amssymb,amsthm,mathtools}
\usepackage{algorithm}
\usepackage[noend]{algorithmic}
\usepackage{microtype}
\usepackage{url}
\usepackage[hidelinks]{hyperref}
\newtheorem{theorem}{Theorem}
\newtheorem{lemma}[theorem]{Lemma}

\newtheorem{definition}[theorem]{Definition}
\DeclareMathOperator{\LO}{LO}
\DeclareMathOperator{\TZ}{TZ}
\newcommand{\E}{\mathbb E}
\newcommand{\ind}{\mathbf{1}}

\title{A Tight Runtime Lower Bound\\for the GSEMO on LOTZ}
\author{%
  \parbox{\dimexpr\textwidth-2\tabcolsep\relax}{%
    \centering
    \normalsize
    Mingfeng Li\textsuperscript{1},\enspace
    Songpan Gao\textsuperscript{1,2},\enspace
    Weijie Zheng\textsuperscript{1,2}\thanks{Corresponding author.},\enspace
    Benjamin Doerr\textsuperscript{3}\\[0.65em]
    \small
    \textsuperscript{1}School of Computer Science and Technology,\\
    State Key Laboratory of Smart Farm Technologies and Systems,\\
    International Research Institute for Artificial Intelligence,\\
    Harbin Institute of Technology, Shenzhen, China\\[0.3em]
    \textsuperscript{2}Pengcheng Laboratory, Shenzhen, China\\[0.3em]
    \textsuperscript{3}Laboratoire d'Informatique (LIX), CNRS, \'Ecole Polytechnique,\\
    Institut Polytechnique de Paris, Palaiseau, France%
  }%
}
\hypersetup{pdfauthor={Mingfeng Li, Songpan Gao, Weijie Zheng, Benjamin Doerr}}
\date{}

\begin{document}
\maketitle

\begin{abstract}
The GSEMO is one of the most extensively studied algorithms in the theory of multi-objective evolutionary computation. For the classic LeadingOnesTrailingZeros (LOTZ) benchmark, an \(O(n^3)\) upper bound on the expected runtime of the GSEMO was established in 2003. However, proving a matching lower bound for the standard mutation rate of \(1/n\) has remained an open problem.

In this work, we prove that the GSEMO requires \(\Omega(n^3)\) fitness evaluations to cover the Pareto front of LOTZ, both in expectation and with probability at least \(1-e^{-\Omega(n)}\). To bound how quickly the GSEMO can find either extreme solution, we analyze an auxiliary process in which each offspring competes only with its parent. With high probability, the GSEMO covers a constant fraction of the Pareto front and still requires \(\Omega(n^3)\) further fitness evaluations to find the first of the two extreme solutions.

Overall, our results close a gap that has persisted for more than two decades in the runtime analysis of the GSEMO on LOTZ.
\end{abstract}


\section{Introduction}\label{sec:intro}

Over the past two decades, considerable progress has been made in the runtime analysis of multi-objective evolutionary algorithms (MOEAs). While early studies focused on relatively simple MOEAs~\cite{LaumannsThieleZitzlerWelzlDeb2002,Giel2003}, more recent work has established runtime guarantees for widely used algorithms such as the NSGA-II~\cite{ZhengDoerr2023NSGAII,CerfDoerrHebrasKahaneWietheger2023}, the NSGA-III~\cite{WiethegerDoerr2023NSGAIII,OprisDangNeumannSudholt2024,Opris2025Multimodal}, the SMS-EMOA~\cite{BianZhouLiQian2023,ZhengDoerr2024SMSEMOA,LiZhengDoerr2025Aging}, and the SPEA2~\cite{RenBianLiQian2024SPEA2,DoerrKrejcaStankovic2026SPEA2}. Runtime analysis has also contributed to a better understanding of how different algorithmic components, such as parent selection~\cite{CovantesOsunaGaoNeumannSudholt2020} and crossover~\cite{DoerrQu2023Crossover}, affect the performance of MOEAs. However, even for simple MOEAs, tight runtime bounds are still missing for some of the most extensively studied benchmark problems.

The global simple evolutionary multi-objective optimizer (GSEMO) introduced by Giel~\cite{Giel2003} is one of the most extensively studied MOEAs in the theory of evolutionary computation. Owing to its simplicity, in particular its population update rule based solely on dominance comparisons, the GSEMO has been analyzed on a wide range of optimization problems~\cite{Neumann2007,HorobaNeumann2009, FriedrichHeHebbinghausNeumannWitt2010,FriedrichNeumann2015,DoerrZheng2021, Qian2021,CerfDoerrHebrasKahaneWietheger2023}. For the classic benchmark problems OneMinMax and CountingOnes\-Counting\-Zeros (COCZ), upper bounds of \(O(n^2\log n)\) on the expected runtime of the GSEMO follow from the analyses of Giel and Lehre~\cite{GielLehre2010} and Qian, Yu, and Zhou~\cite{QianYuZhou2013}, respectively. Matching lower bounds were established more than a decade later for OneMinMax~\cite{BossekSudholt2023} and COCZ~\cite{DoerrKrejcaOpris2025}.

However, for another classic benchmark problem, LeadingOnesTrailingZeros (LOTZ), matching lower bounds were known only for sufficiently small mutation rates. Giel~\cite{Giel2003} proved an \(O(n^3)\) upper bound on the expected runtime of the GSEMO in 2003. Ten years later, Qian, Yu, and Zhou~\cite{QianYuZhou2013} provided experimental evidence suggesting that this bound is tight. In the same year, Doerr, Kodric, and Voigt~\cite{DoerrKodricVoigt2013} observed that Giel's analysis yields an upper bound of \(O(n^2/p)\) for mutation rates \(p\leq 1/n\) and proved that this bound is tight for \(p<n^{-7/4}\). Until now, it has remained open whether the \(O(n^3)\) upper bound is tight for the standard mutation rate of \(1/n\).

The two objectives of LOTZ are to maximize the number of leading ones and the number of trailing zeros. Consider a non-Pareto-optimal solution with a linear number of trailing zeros. At the small mutation rates considered by Doerr et al.~\cite{DoerrKodricVoigt2013}, an offspring with more leading ones dominates its parent with high probability. At the standard mutation rate, however, conditional on increasing the number of leading ones, at least one trailing zero is flipped with constant probability. The parent and offspring are then incomparable and may both remain in the population, making it more difficult to control the number of individuals progressing towards the all-ones solution.

In this work, we prove that the GSEMO with the standard mutation rate of \(1/n\) requires \(\Omega(n^3)\) fitness evaluations in expectation to cover the Pareto front of LOTZ. This matches the \(O(n^3)\) upper bound established by Giel~\cite{Giel2003} and, for the variant considered here, by Bian, Qian, and Tang~\cite{BianQianTang2018}. We further show that the same asymptotically tight bound holds with probability at least \(1-e^{-\Omega(n)}\). In fact, our analysis shows that even finding either of the two extreme solutions \(0^n\) and \(1^n\) requires \(\Omega(n^3)\) fitness evaluations in expectation and with high probability.

The main idea of our proof is to compare the time needed to reach the Pareto front with the time needed to find either extreme solution. We show that, with high probability, the GSEMO still needs \(\Omega(n^3)\) fitness evaluations to find either extreme after covering a constant fraction of the Pareto front.

In their analysis for small mutation rates, Doerr et al.~\cite{DoerrKodricVoigt2013} considered an artificial population in which offspring compete only with their parents. Following Doerr et al.~\cite{DoerrKrejcaOpris2025}, we add dummy individuals to the population so that the probability of selecting each individual is independent of the population size. For any fixed time, we bound the probability that the population of the delayed GSEMO contains a given solution by the expected number of individuals equal to that solution in our comparison processes at that time. This allows us to analyze each line of descent separately and to track the conditional probabilities of ones at positions whose values are not determined by the current objective values.

The comparison of expected population weights in Lemma~\ref{lem:one-step} does not rely on any specific property of LOTZ. We expect this argument to be useful in proving runtime lower bounds for the GSEMO on other optimization problems~as~well.

\section{Preliminaries}
\label{sec:preliminaries}

\subsection{Multi-Objective Optimization}
\label{sec:multi-objective}

We consider bi-objective optimization problems \(f=(f_1,f_2)\colon\{0,1\}^n\to\mathbb{R}^2\), where both objectives are to be maximized. For two solutions \(x,y\in\{0,1\}^n\), we say that \(x\) \emph{weakly dominates} \(y\), denoted by \(x\succeq y\), if \(f_i(x)\geq f_i(y)\) for both \(i\in\{1,2\}\). If, in addition, \(f(x)\neq f(y)\), we say that \(x\) \emph{strictly dominates} \(y\), denoted by \(x\succ y\). Two solutions are called \emph{incomparable} if neither weakly dominates the other.

A solution is \emph{Pareto optimal} if no other solution in the search space strictly dominates it. The \emph{Pareto set} consists of all Pareto-optimal solutions, and their objective values form the \emph{Pareto front}. We say that a population \emph{covers the Pareto front} if it contains at least one solution for each objective value on the Pareto front.

As is common in the theory of evolutionary computation~\cite{ZhouYuQian2019,DoerrNeumann2020}, we measure the runtime of an MOEA by the number of fitness evaluations until its population first covers the entire Pareto front.

\subsection{The LOTZ Problem}
\label{sec:lotz}

The LOTZ problem~\cite{LaumannsThieleZitzler2004} extends the classic LeadingOnes problem by introducing the number of trailing zeros as a second objective. The formal definition is as follows.

\begin{definition}[LOTZ]\label{def:lotz}
For any \(x=(x_1,\ldots,x_n)\in\{0,1\}^n\), the LOTZ function is defined by \(\operatorname{LOTZ}(x)=(\LO(x),\TZ(x))\), where
\[
\LO(x)=\sum_{i=1}^{n}\prod_{j=1}^{i}x_j
\quad\text{and}\quad
\TZ(x)=\sum_{i=1}^{n}\prod_{j=i}^{n}(1-x_j).
\]
\end{definition}

The following lemma characterizes the Pareto set and the Pareto front of LOTZ.

\begin{lemma}[Laumanns, Thiele, and Zitzler~{\cite{LaumannsThieleZitzler2004}}]
\label{lem:lotz-properties}
The Pareto set of LOTZ is \(\{1^i0^{n-i}\mid i\in\{0,\ldots,n\}\}\), and the Pareto front is \(\{(i,n-i)\mid i\in\{0,\ldots,n\}\}\).
\end{lemma}

Let \(a=\LO(x)\) and \(c=n-\TZ(x)\). The first zero of \(x\) is at position \mbox{\(a+1\)} if \(a<n\), and its last one is at position \(c\) if \(c>0\). We call these bits the \emph{critical bits} of \(x\), since improving either objective requires flipping the corresponding bit.

\begin{samepage}
By Lemma~\ref{lem:lotz-properties}, \(x\) is Pareto optimal if and only if \(a=c\). In this case, \(x\) is uniquely determined by its objective values. Otherwise, \(c\geq a+2\), and the solutions with the same objective values as \(x\) are precisely those of the form \(1^a0u10^{n-c}\), where \(u\in\{0,1\}^{c-a-2}\). We call the bits in \(u\) \emph{hidden bits}, since the two objective values do not determine them.
\end{samepage}

\subsection{The GSEMO}
\label{sec:algorithm-gsemo}

The GSEMO starts with a single solution chosen uniformly at random from \(\{0,1\}^n\). In each iteration, it selects a parent uniformly at random from the population and generates an offspring via standard bit mutation with rate \(1/n\). The offspring is accepted if and only if no individual in the population strictly dominates it. If accepted, the offspring enters the population and replaces all individuals it weakly dominates. The pseudocode of the algorithm is given in Algorithm~\ref{alg:gsemo}.

\begin{algorithm}[H]
\caption{The GSEMO}\label{alg:gsemo}
\small
\begin{algorithmic}[1]
\STATE Initialize \(x\in\{0,1\}^n\) uniformly at random and set \(P_0\leftarrow\{x\}\).
\FOR{\(t=0,1,2,\ldots\)}
  \STATE Select an individual \(x\) uniformly at random from \(P_t\).
  \STATE Generate \(y\) by flipping each bit of \(x\) independently
    with probability \(1/n\).
  \IF{\(\nexists z\in P_t\colon z\succ y\)}
    \STATE \(P_{t+1}\leftarrow(P_t\setminus\{z\in P_t\mid y\succeq z\})\cup\{y\}\).
  \ELSE
    \STATE \(P_{t+1}\leftarrow P_t\).
  \ENDIF
\ENDFOR
\end{algorithmic}
\end{algorithm}

By the population update rule, the individuals in the population are pairwise incomparable at all times. We recall the following two properties of the GSEMO.

\begin{lemma}[Giel~{\cite{Giel2003Report}}]
\label{lem:population-size}
The population size of the GSEMO on LOTZ is at most \(n+1\). Moreover, once a point on the Pareto front is covered, it remains covered.
\end{lemma}

\section{Runtime Analysis}\label{sec:results}

\begin{samepage}
As discussed in the introduction, the expected runtime of the GSEMO on LOTZ is known to be \(O(n^3)\). In this section, we prove a matching lower bound, both in expectation and with high probability.

\begin{theorem}\label{thm:runtime}
Consider the GSEMO optimizing LOTZ. Then the number of fitness evaluations until the population covers the entire Pareto front is \(\Omega(n^3)\) both in expectation and with probability at least \(1-e^{-\Omega(n)}\).
\end{theorem}
\end{samepage}

To prove Theorem~\ref{thm:runtime}, we show that, with probability at least \(1-e^{-\Omega(n)}\), the GSEMO reaches the Pareto front \(\Omega(n^3)\) fitness evaluations before it finds either of the two extreme solutions \(0^n\) and \(1^n\). In the following, we focus on \(1^n\). By symmetry, the same arguments apply to \(0^n\).

Since the GSEMO may also find \(1^n\) by mutating a non-Pareto-optimal solution, we need to consider the progress of all individuals towards \(1^n\). However, when the population is small, the more frequent selection of each individual can speed up both the approach to \(1^n\) and the search for a Pareto-optimal solution. Following the approach of Doerr et al.~\cite{DoerrKrejcaOpris2025} and Li et al.~\cite{LiChengZhengDoerr2026MultiValued}, we consider a \emph{delayed GSEMO} to compare these two rates of progress. In each step, we temporarily add \(n+1-|P|\) dummy individuals to the population \(P\), so that each individual is selected as a parent with probability \(1/(n+1)\). Selecting a dummy individual results in an idle step without a fitness evaluation. Omitting these idle steps gives the original GSEMO.

We first derive an upper bound on the time needed to reach the Pareto front. We then use a comparison process to derive a lower bound on the time needed to find \(1^n\). Since both bounds are of order \(n^3\), we need sufficiently precise estimates of their leading constants.

By carefully estimating the leading constants in the two runtime bounds, we show that, with high probability, the delayed GSEMO reaches the Pareto front \(\Omega(n^3)\) steps before it first finds \(1^n\).

Finally, in Section~\ref{sec:proof-runtime}, we translate this result into a runtime lower bound for the original GSEMO. We show that, with high probability, the population already contains \(\Omega(n)\) Pareto-optimal solutions while \(\Omega(n^3)\) of these steps still remain. Consequently, a constant fraction of the remaining steps result in fitness evaluations with high probability.

\subsection{An Upper Bound on the Remaining Time to Reach the Pareto Front}
\label{sec:arrival}

The following lemma bounds the number of steps needed to reach the Pareto front starting from a population containing an individual whose two objective values sum to at least \(n-k\).

\begin{lemma}\label{lem:arrival}
Consider the delayed GSEMO optimizing LOTZ. Let \(k\) be an integer with \(2\leq k\leq n\). Suppose that the current population contains an individual \(x\) with \(\LO(x)+\TZ(x)\geq n-k\). Then, with probability at least \(1-e^{-\Omega(k)}\), the algorithm reaches the Pareto front in at most \(\frac{9e}{20}kn^2\) steps.
\end{lemma}

\begin{proof}
We use drift analysis to study the progress of an individual \(x\) with \(\LO(x)+\TZ(x)\geq n-k\) towards the Pareto front. Whenever an offspring \(y\) replaces \(x\), we update \(x\) to \(y\).

As long as no Pareto-optimal solution has been found, we define
\[
 \Phi_t=\LO(x)+\TZ(x)+\frac{I}{3},
 \qquad I=\ind\{x_{a+2}=1\},
\]
where \(a=\LO(x)\). Otherwise, we set \(\Phi_t=n\). Note that \(\Phi_0\geq n-k\) and that the potential reaches \(n\) precisely when the first Pareto-optimal solution is found.

Consider any \(t\) with \(\Phi_t<n\) and condition on the history of the algorithm up to time \(t\). To derive a tail bound, we estimate \(\E[e^{-\lambda(\Phi_{t+1}-\Phi_t)}-1]\) for a sufficiently small constant \(\lambda>0\).

If \(x\) is not replaced, the potential cannot decrease, giving a nonpositive contribution to the above expectation. We consider separately replacements of \(x\) by offspring of \(x\) and by offspring of other individuals.

Let \(q\) denote the probability of selecting \(x\) as the parent and flipping only a given bit. We have
\[
 q=\frac{1}{n(n+1)}
 \left(1-\frac1n\right)^{n-1}.
\]

We first consider offspring of \(x\). Let \(c=n-\TZ(x)\) and suppose that \(c>a+2\). For each of the three positions \(a+1\), \(c\), and \(a+2\), consider the event that \(x\) is selected, all its leading ones and trailing zeros remain unchanged, and only the specified bit among these three bits is flipped. The remaining bits are unrestricted. These three events have the same probability, which is at least \(q\).

Flipping the bit at position \(a+1\) increases \(\LO\) by at least \(1+I\). Since the additional term can decrease by at most \(I/3\), the potential increases by at least \(1+2I/3\). Flipping the bit at position \(c\) increases \(\TZ\) by at least one and leaves \(x_{a+2}\) unchanged, giving an increase in the potential of at least one.

Flipping the bit at position \(a+2\) preserves both objective values. The offspring therefore replaces \(x\), changing \(I\) to \(1-I\) and hence the potential by \((1-2I)/3\). This event covers all possible decreases in the potential caused by offspring of \(x\), since such a decrease requires both objective values to remain unchanged and \(I\) to decrease from one to zero.

Using these three lower bounds on the change in the potential, we obtain
\[
 \begin{aligned}
 &e^{-\lambda(1+2I/3)}+e^{-\lambda}
 +e^{-\lambda(1-2I)/3}-3\\
 &=-\lambda\left(1+\frac{2I}{3}
 +1+\frac{1-2I}{3}\right)+O(\lambda^2)\\
 &=-\frac73\lambda+O(\lambda^2).
 \end{aligned}
\]
The coefficient \(1/3\) in the potential was chosen so that the terms depending on \(I\) cancel when adding these three lower bounds. Since the three events are equally likely and the above sum is negative for sufficiently small \(\lambda>0\), their total contribution to the expectation is at most \(q(-7\lambda/3+O(\lambda^2))\).

If \(c=a+2\), flipping either critical bit alone produces a Pareto-optimal solution, increasing the potential by \(5/3\). Each of these two mutations occurs with probability \(q\), and no decrease in the potential is possible since there are no hidden bits. The corresponding contribution is \(2q(e^{-5\lambda/3}-1)=q(-10\lambda/3+O(\lambda^2))\).

Consequently, in either case, the contribution of offspring of \(x\) to the above expectation is at most
\[
 q\left(-\frac73\lambda+O(\lambda^2)\right)
 \leq-\frac{23}{10}\lambda q
\]
for a sufficiently small constant \(\lambda>0\).

We next consider replacements of \(x\) by offspring of another individual \(y\). An offspring replaces \(x\) if and only if its first \(a\) bits are ones and its last \(n-c\) bits are zeros. Indeed, any offspring satisfying these conditions is accepted, since any individual strictly dominating it would also strictly dominate \(x\).

Since \(x\) and \(y\) are incomparable, we have \(y_{a+1}=1\) or \(y_c=0\). The flip of the corresponding bit is independent of whether the offspring replaces \(x\). Hence, conditional on replacing \(x\), the offspring strictly dominates \(x\) with probability at least \(1-1/n\).

In this case, the sum of the objective values increases by at least one, whereas the additional term decreases by at most \(1/3\). Hence, the potential increases by at least \(2/3\). In the remaining case, the potential decreases by at most \(1/3\).

Consequently, conditional on the replacement of \(x\) by an offspring of \(y\), we have
\[
 \begin{aligned}
 \E[e^{-\lambda(\Phi_{t+1}-\Phi_t)}-1]
 &\leq \left(1-\frac1n\right)e^{-2\lambda/3}
 +\frac1n e^{\lambda/3}-1\\
 &=-\left(\frac23-\frac1n\right)\lambda
 +O(\lambda^2)\leq 0.
 \end{aligned}
\]

Combining the two estimates, we obtain
\[
 \E\left[e^{-\lambda(\Phi_{t+1}-\Phi_t)}\right]
 \leq 1-\frac{23}{10}\lambda q.
\]

Let \(h=\lfloor(9e/20)kn^2\rfloor\). Since the above estimate holds for any history with \(\Phi_t<n\) and \(n-\Phi_0\leq k\), applying the general drift theorem of Lehre and Witt~\cite{LehreWitt2021} to \(n-\Phi_t\) yields
\[
 \begin{aligned}
 \Pr(\Phi_h<n)
 &\leq e^{\lambda k}
 \left(1-\frac{23}{10}\lambda q\right)^h\\
 &\leq\exp\left(\lambda\left(k-\frac{23}{10}qh\right)\right)\\
 &=e^{-\Omega(k)},
 \end{aligned}
\]
where the last equality follows from \(qh=(9/20+o(1))k\) and \(\frac{23}{10}\cdot\frac9{20}=\frac{207}{200}>1\). Consequently, with probability at least \(1-e^{-\Omega(k)}\), the delayed GSEMO reaches the Pareto front within \(h\) steps.
\end{proof}

\subsection{A Lower Bound on the Time to Find \texorpdfstring{\(1^n\)}{1\textasciicircum n}}
\label{sec:time-to-close-solution}

In this section, we show that, with high probability, the delayed GSEMO needs \(\Omega(n^3)\) additional steps to find \(1^n\) after it first reaches the Pareto front.

To bound the probability that the population contains \(1^n\) at a given time, we first introduce a comparison process (Section~\ref{sec:lines-of-descent}). We then bound the expected total weight of the population after one step of this process (Section~\ref{sec:weight-growth}). Finally, we combine these estimates with Lemma~\ref{lem:arrival} to compare the rates of progress towards the Pareto front and towards \(1^n\) (Section~\ref{sec:minimum-distance}).

\subsubsection{The Comparison Process}
\label{sec:lines-of-descent}

Competition between individuals makes it difficult to analyze the population dynamics of the delayed GSEMO. We therefore introduce a comparison process in which each offspring competes only with its parent. The population is a multiset, and identical solutions are treated as distinct individuals. The pseudocode of the comparison process is given in Algorithm~\ref{alg:comparison}.

\begin{algorithm}[H]
\caption{The Comparison Process Starting from \(x_0\)}\label{alg:comparison}
\small
\begin{algorithmic}[1]
\STATE Set \(P\gets\{x_0\}\).
\FOR{\(t=0,1,2,\ldots\)}
  \STATE Select each individual in \(P\) independently with probability \(1/(n+1)\).
  \FOR{\textbf{each} selected individual \(x\)}
    \STATE Generate \(y\) by flipping each bit of \(x\) independently
      with probability \(1/n\).
    \IF{\(y\succeq x\)}
      \STATE Replace \(x\) by \(y\) in \(P\).
    \ELSIF{\(x\) and \(y\) are incomparable}
      \STATE Add \(y\) to \(P\).
    \ENDIF
  \ENDFOR
\ENDFOR
\end{algorithmic}
\end{algorithm}

In the delayed GSEMO and Algorithm~\ref{alg:comparison}, each individual produces an offspring with probability \(1/(n+1)\) in each step. Hence, retaining additional individuals does not affect the selection probabilities of the other individuals. In Algorithm~\ref{alg:comparison}, however, individuals are selected independently, allowing several offspring to be generated in the same step.

To analyze the delayed GSEMO, we start a separate comparison process from each individual in its current population. The following lemma gives an upper bound on the expected total weight after one step of the delayed GSEMO.

\pagebreak[2]
\begin{samepage}
\begin{lemma}\leavevmode\label{lem:one-step}
Let \(\widetilde P_t\) denote the population of the delayed GSEMO optimizing LOTZ at time \(t\). For each \(x\in\{0,1\}^n\), let \(S_x\) denote the population obtained after one step of the comparison process starting from \(x\). Let \(g\colon\{0,1\}^n\to\mathbb R_{\geq 0}\) be a weight function. Then, for all \(t\geq 0\),
\[
 \E\left[
 \sum_{y\in\widetilde P_{t+1}}g(y)
 \,\middle|\,\widetilde P_t
 \right]
 \leq
 \sum_{x\in\widetilde P_t}
 \E\left[\sum_{y\in S_x}g(y)\right].
\]
\end{lemma}
\end{samepage}

\begin{proof}
When starting from the same individual, the delayed GSEMO and the comparison process have the same population distribution after one step. For each \(x\in\widetilde P_t\), the probability of selecting \(x\) as the parent is \(1/(n+1)\) both in \(\widetilde P_t\) and in \(\{x\}\). We can therefore generate \(S_x\) using the random choices made in step \(t+1\). If \(x\) is selected, we obtain \(S_x\) by updating the population \(\{x\}\) with the offspring generated in this step. Otherwise, we set \(S_x=\{x\}\).

Under this construction, any offspring of \(x\) accepted by the delayed GSEMO also belongs to \(S_x\), since it is not strictly dominated by \(x\). Moreover, if \(x\notin S_x\), its offspring weakly dominates \(x\). Since no individual in \(\widetilde P_t\) strictly dominates \(x\), none can strictly dominate its offspring either. Hence, the offspring also replaces \(x\) in the original population. Consequently, \(\widetilde P_{t+1}\subseteq\bigcup_{x\in\widetilde P_t}S_x\). Since \(g\) is nonnegative, we obtain
\[
 \sum_{y\in\widetilde P_{t+1}}g(y)
 \leq
 \sum_{x\in\widetilde P_t}\sum_{y\in S_x}g(y).
\]
Taking expectations on both sides conditional on \(\widetilde P_t\) proves the lemma.
\end{proof}

For a fixed solution \(y\), taking \(g(x)=\mathbf1\{x=y\}\) in Lemma~\ref{lem:one-step} bounds the probability that the next population of the delayed GSEMO contains \(y\) by the expected number of individuals equal to \(y\) in the comparison processes. To estimate this number for \(y=1^n\) over several steps, we study how the distribution of the hidden bits changes in one step of the comparison process.

\begin{samepage}
\begin{lemma}\leavevmode\label{lem:product-law}
Consider one step of Algorithm~\ref{alg:comparison} starting from a random solution \(X\) with fixed objective values and independent bits satisfying \(\Pr(X_j=1)=q_j\) for all \(j\in\{1,\ldots,n\}\). Given that the parent \(X\) is retained, its hidden bits remain independent, and each hidden bit \(X_j\) equals \(1\) with probability \(q_j\). Given that an offspring \(Y\) with specified objective values is accepted, its hidden bits are independent, and each hidden bit \(Y_j\) equals \(1\) with probability \mbox{\((1-1/n)q_j+(1-q_j)/n\)}.
\end{lemma}
\end{samepage}

\begin{proof}
By Algorithm~\ref{alg:comparison}, \(X\) is replaced if and only if it is selected and none of its leading ones or trailing zeros is flipped. Since the positions of these bits are fixed by the objective values of \(X\), whether \(X\) is retained is independent of the values of its hidden bits. Hence, its hidden bits remain independent with \mbox{\(\Pr(X_j=1\mid X\text{ is retained})=q_j\)}.

Suppose that \(X\) produces an offspring \(Y\). Since the bits of \(X\) are independent and each bit is flipped independently, the bits of \(Y\) are also independent. As the objective values of \(X\) are fixed, whether \(Y\) is accepted depends only on its objective values. Conditioning on these values imposes no restrictions on the hidden bits of \(Y\). Hence, its hidden bits remain independent, and each hidden bit \(Y_j\) equals \(1\) with probability \mbox{\((1-1/n)q_j+(1-q_j)/n\)}.
\end{proof}

Each individual in Algorithm~\ref{alg:comparison} has a unique line of descent. Its record starts with the initial individual \(x_0\). At each step along this line, we record whether it follows a retained parent or an accepted offspring. In the latter case, we also record the objective values of the offspring. When following a retained parent, we do not record whether its offspring was accepted.

By repeated application of Lemma~\ref{lem:product-law}, conditional on this record alone, the corresponding individual has fixed objective values and independent bits. We denote its vector of bit probabilities by \(q=(q_1,\ldots,q_n)\).

\subsubsection{Bounding the Expected Total Weight}
\label{sec:weight-growth}

To measure the progress of the individuals in Algorithm~\ref{alg:comparison} towards \(1^n\), we assign a nonnegative weight to each individual. Whenever \(1^n\) is present, the total weight of the population is at least the weight of \(1^n\). Hence, the probability that the population contains \(1^n\) is at most the expected total weight divided by the weight of \(1^n\).

For an individual \(X\), let \(q_j\) denote the probability that \(X_j=1\) given the record of \(X\). We use \(b_j=\max\{2q_j-1,0\}\) to measure the bias of bit \(j\) towards one. Let \(a=\mathrm{LO}(X)\) and \(c=n-\mathrm{TZ}(X)\), and define
\[
 S_X=\sum_{j=1}^n b_j,\qquad
 D_X=\sum_{j=a+2}^{c-1}b_j,
\]
where an empty sum is zero. The hidden bits contribute \(D_X\) to \(S_X\). The remaining contribution comes from the ones determined by the objective values of \(X\). Thus,
\[
 S_X=
 \begin{cases}
 a+1+D_X,&X\text{ is not Pareto optimal},\\
 a,&X\text{ is Pareto optimal}.
 \end{cases}
\]

Let \(\eta=1/40\) and \(d=\lfloor\eta^3n\rfloor\). In the following, we assume that \(n\) is sufficiently large, so that \(d\geq1\). We define the weight of \(X\) as
\[
 w_X=\frac{\exp\bigl(\eta(S_X-n+d)\bigr)}{1+D_X/d}.
\]
We assign a large weight to individuals for which \(S_X\) is close to \(n\). For \(1^n\), we have \(S_X=n\) and \(D_X=0\), giving a weight of \(e^{\eta d}\). For a given value of \(S_X\), however, we assign a smaller weight to individuals with a larger \(D_X\). When a leading one of \(X\) becomes a hidden bit of its offspring \(Y\), it still contributes almost one to \(S_Y\), but now also contributes to \(D_Y\). The denominator thus limits the increase in total weight when Algorithm~\ref{alg:comparison} retains both individuals.

To bound the expected total weight after several steps, we first analyze a single step of Algorithm~\ref{alg:comparison} starting from one individual.

\begin{lemma}\label{lem:weight-growth}
Let \(X\) be a random solution with fixed objective values and independent bits satisfying \(\Pr(X_j=1)=q_j\) for all \(j\in\{1,\ldots,n\}\). Let \(W\) denote the total weight of the population obtained after one step of Algorithm~\ref{alg:comparison} starting from \(\{X\}\), and let \(\delta=1/(n(n+1))\). For all sufficiently large \(n\),
\[
 \mathbb E[W]\leq
 \left(1+\delta\left(\frac32-\frac{D_X}{160}\right)\right)w_X.
\]
For a non-Pareto-optimal \(X\) with \(w_X\geq e^{-3d/2}\), we also have
\[
 \mathbb E[W]\leq
 \left(1+\frac{\delta}{50}\right)w_X.
\]
\end{lemma}

\begin{proof}
Since the initial population consists of a single solution \(X\), its total weight is \(w_X\). Let \(Y\) denote the offspring of \(X\), if generated. Recall from Lemma~\ref{lem:product-law} that a retained parent keeps its bit probabilities and hence its weight \(w_X\). If \(X\) is not selected or its offspring is rejected, the total weight remains unchanged. If \(Y\) replaces \(X\), the new total weight is \(w_Y\). If \(X\) and \(Y\) are incomparable, it is \(w_X+w_Y\).

To estimate the relative change in total weight, we first consider the ratio of the offspring's weight to that of its parent. Write \(a_Y=\mathrm{LO}(Y)\) and \(c_Y=n-\mathrm{TZ}(Y)\), and let \(S_Y\) and \(D_Y\) denote the corresponding sums for \(Y\). By definition,
\[
 \frac{w_Y}{w_X}
 =\frac{d+D_X}{d+D_Y}\,e^{\eta(S_Y-S_X)}.
\]

Our analysis depends on whether the number of leading ones increases. When it increases, several previously hidden bits can become leading ones in a single step, increasing the exponential factor. For all other accepted offspring, we show that \(S_Y\leq S_X\) and examine how the change in the contribution of the hidden bits affects the weight ratio.

\medskip
\noindent
\textbf{Revealing additional leading ones.} First suppose that \(a_Y>a\). Such an offspring is always accepted, and its first \(a+1\) bits are ones. The last one of \(Y\) contributes one to \(S_Y\) regardless of whether it is a leading one. To avoid counting it twice, we fix its position \(c_Y\) and consider this position separately.

Consider the bits \(Y_{a+2},\ldots,Y_{c_Y-1}\) from left to right, stopping at the first zero, if any. Conditioning on \(a_Y>a\) and the given value of \(c_Y\) imposes restrictions only on positions outside this sequence. Hence, the bits in the sequence remain independent, and the probability that each bit is one remains unchanged.

Recall that position \(j\) contributes \(b_j=\max\{2q_j-1,0\}\) to \(S_X\). Each consecutive one at the beginning of the sequence contributes one to \(S_Y\), whereas the first zero, if present, contributes zero. Let \(V\) denote the total contribution to \(S_Y-S_X\) of the flip of the first zero of \(X\), the consecutive ones at the beginning of the sequence, and the first zero of the sequence, if present. Since the first zero in this sequence, if any, is at position \(a_Y+1\), we have
\[
 V=1+\sum_{j=a+2}^{\min\{a_Y+1,c_Y-1\}}(Y_j-b_j).
\]

Since the weight ratio contains \(e^{\eta(S_Y-S_X)}\), we first bound \(\mathbb E[e^{\eta V}]\). We use the observation that a bit very likely to equal one already contributes nearly one to \(S_X\). Becoming a leading one therefore adds little to its contribution.

As in the proof of Lemma~\ref{lem:product-law}, for every position \(j\) in the sequence, we have
\[
 \Pr(Y_j=1)
 =\left(1-\frac1n\right)q_j+\frac{1-q_j}{n}.
\]
Recalling the definition of \(b_j\), we obtain
\[
 2\Pr(Y_j=1)-1
 =\left(1-\frac2n\right)(2q_j-1)
 \leq b_j,
\]
that is, \(1-b_j\leq2\Pr(Y_j=0)\).

Thus, the larger the contribution of a leading one at a given position to \(V\), the more likely we are to encounter a zero at this position and stop. We exploit this relation to prove by induction on the length of the sequence that \(\mathbb E[e^{\eta V}]\leq C\) for a constant \(C>1\) independent of the sequence length and to be determined below. For the empty sequence, we have \(V=1\), which requires \(C\geq e^\eta\).

For a nonempty sequence, let \(Y_j\) be its first bit. If \(Y_j=0\), we stop at this position and have \(V=1-b_j\). If \(Y_j=1\), subtracting its contribution \(1-b_j\) from \(V\) leaves the initial contribution of one and the contributions of the remaining bits. By independence, the induction hypothesis applies to this shorter sequence. Conditioning on the first bit gives
\[
 \begin{aligned}
  \mathbb E[e^{\eta V}]
  &\leq e^{\eta(1-b_j)}
  \bigl(\Pr(Y_j=0)+C\Pr(Y_j=1)\bigr)\\
  &=Ce^{\eta(1-b_j)}
  \left(1-\left(1-\frac1C\right)\Pr(Y_j=0)\right)\\
  &\leq C\exp\left(
  \eta(1-b_j)-\left(1-\frac1C\right)\Pr(Y_j=0)
  \right)\\
  &\leq C\exp\left(
  \left(2\eta-1+\frac1C\right)\Pr(Y_j=0)
  \right),
 \end{aligned}
\]
where the last two inequalities follow from \(1-x\leq e^{-x}\) and \(1-b_j\leq2\Pr(Y_j=0)\), respectively. Choosing \(C=1/(1-2\eta)\) makes the exponent in the last line zero. Since \(e^{-\eta}\geq1-\eta\geq1-2\eta\), this choice also satisfies \(C\geq e^\eta\), completing the induction.

We now consider the positions not yet counted in \(V\). The first \(a\) ones contribute equally to \(S_X\) and \(S_Y\). If the sequence contains a zero, all subsequent bits of this sequence are hidden in \(Y\). By Lemma~\ref{lem:product-law}, conditional on the objective values of \(Y\), each such bit \(Y_j\) equals one with probability \((1-1/n)q_j+(1-q_j)/n\). Its contribution to \(S_Y\) is therefore
\[
 \max\left\{
 \left(1-\frac2n\right)(2q_j-1),0
 \right\}
 =\left(1-\frac2n\right)b_j
 \leq b_j.
\]

It remains to consider the suffix starting at position \(c_Y\). If \(c_Y=a+1\), the last one has already been counted in \(V\), and the subsequent zeros cannot increase the sum.

If \(c_Y>a+1\), the suffix starting at \(c_Y\) contributes exactly one to \(S_Y\). If \(c_Y\leq c\), the same suffix of \(X\) contains the one at position \(c\) and contributes at least one to \(S_X\). If \(c_Y>c\), this suffix of \(X\) consists entirely of zeros. Only in the latter case do we have to add one to \(V\). Altogether,
\[
 S_Y-S_X\leq V+\mathbf1\{c_Y>c\}.
\]

Since \(D_Y\geq0\), we have \((d+D_X)/(d+D_Y)\leq1+D_X/d\).

Combining this inequality with the estimates for \(S_Y-S_X\) and \(\mathbb E[e^{\eta V}]\) gives
\begin{equation}\label{eq:revealing-ones}
 \begin{aligned}
  &\mathbb E\left[
  \frac{w_Y}{w_X}\,\middle|\,a_Y>a,c_Y
  \right]\\
  &\quad\leq
  \left(1+\frac{D_X}{d}\right)
  \mathbb E\left[
  e^{\eta(S_Y-S_X)}\mid a_Y>a,c_Y
  \right]\\
  &\quad\leq
  \left(1+\frac{D_X}{d}\right)
  e^{\eta\mathbf1\{c_Y>c\}}
  \mathbb E\left[e^{\eta V}\mid a_Y>a,c_Y\right]\\
  &\quad\leq
  \left(1+\frac{D_X}{d}\right)
  \frac{e^{\eta\mathbf1\{c_Y>c\}}}{1-2\eta}.
 \end{aligned}
\end{equation}

Recall that the relative change in total weight is \(w_Y/w_X-1\) if the offspring replaces its parent and \(w_Y/w_X\) if both are retained. We now take the probabilities of these events into consideration.

Note that both statements of the lemma bound \(\mathbb E[W]-w_X\) by a multiple of \(\delta w_X\). We therefore write
\[
 \mathbb E[W]=(1+\delta G)w_X.
\]
Since \(X\) is selected with probability \(1/(n+1)\) and \(W=w_X\) otherwise, we obtain
\[
 \begin{aligned}
  G
  &=\frac{\mathbb E[W]-w_X}{\delta w_X}\\
  &=n\,\mathbb E\left[
  \frac{W-w_X}{w_X}\,\middle|\,
  X\text{ is selected}
  \right].
 \end{aligned}
\]
It therefore suffices to show that \(G\leq3/2-D_X/160\) for all \(X\) and that \(G\leq1/50\) whenever \(X\) is not Pareto optimal and \(w_X\geq e^{-3d/2}\). In the following, we condition on the selection of \(X\).

\medskip
\noindent
\textbf{Non-Pareto-optimal parents.} Suppose that \(X\) is not Pareto optimal, so \(c\geq a+2\). We distinguish two cases according to whether the number of leading ones increases.

\emph{Case 1. \(a_Y>a\).} The event \(a_Y>a\) occurs exactly when mutation preserves the first \(a\) ones and flips the first zero. Hence, \(\Pr(a_Y>a)=(1-1/n)^a/n\).

If \(c_Y\leq c\), the offspring replaces its parent. If \(c_Y>c\), they are incomparable and both are retained. By~\eqref{eq:revealing-ones},
\[
 \begin{aligned}
  &\mathbb E\left[
  \frac{W-w_X}{w_X}\,\middle|\,a_Y>a,c_Y
  \right]\\
  &\quad=
  \mathbb E\left[
  \frac{w_Y}{w_X}\,\middle|\,a_Y>a,c_Y
  \right]
  -\mathbf1\{c_Y\leq c\}\\
  &\quad\leq
  \left(1+\frac{D_X}{d}\right)
  Ce^{\eta\mathbf1\{c_Y>c\}}
  -\mathbf1\{c_Y\leq c\}\\
  &\quad\leq
  \frac1{19}
  +1.08\,\mathbf1\{c_Y>c\}
  +1.08\,\frac{D_X}{d}.
 \end{aligned}
\]
The last inequality uses \(C-1=1/19\) and \(C\leq e^\eta C<1.08\).

The above upper bound depends on \(c_Y\) only through the indicator \(\mathbf1\{c_Y>c\}\). To take the expectation over \(c_Y\), we therefore consider the probability that \(c_Y>c\) given \(a_Y>a\). The event \(c_Y>c\) occurs exactly when at least one trailing zero of \(X\) flips. As \(c\geq a+2\), these positions are disjoint from the first \(a+1\) positions that determine whether \(a_Y>a\). Hence,
\[
 \Pr(c_Y>c\mid a_Y>a)
 =1-\left(1-\frac1n\right)^{n-c}
 \leq\frac{n-c}{n}.
\]
Taking the expectation over \(c_Y\) and multiplying by \(n\Pr(a_Y>a)\), we bound the contribution of Case 1 to \(G\) by
\[
 \begin{aligned}
  &n\Pr(a_Y>a)
  \left(
  \frac1{19}+1.08\frac{n-c}{n}
  +1.08\frac{D_X}{d}
  \right)\\
  &\qquad\leq
  e^{-a/n}\left(
  \frac1{19}+1.08\frac{n-c}{n}
  \right)+1.08\frac{D_X}{d},
 \end{aligned}
\]
where we used \(n\Pr(a_Y>a)=(1-1/n)^a\leq e^{-a/n}\leq1\).

\emph{Case 2. \(a_Y\leq a\).} A rejected offspring leaves the total weight unchanged. We therefore consider only accepted offspring. For such offspring, we have \(c_Y\leq c\), since an offspring with no more leading ones and fewer trailing zeros than its parent would be strictly dominated by the parent.

We first show that \(S_Y\leq S_X\). All leading ones of \(Y\) are also leading ones of \(X\). Positions fixed to zero by the objective values of \(Y\) contribute zero. Recall that each hidden position \(j\) of \(Y\) contributes \((1-2/n)b_j\leq b_j\) to \(S_Y\). This accounts for all positions if \(Y\) is Pareto optimal. Otherwise, it remains to consider the last one of \(Y\). The suffix starting at position \(c_Y\) contributes one to \(S_Y\) and, since \(c_Y\leq c\), at least one to \(S_X\). This proves \(S_Y\leq S_X\).

Let \(r=a-a_Y\geq0\) denote the number of leading ones lost in the mutation. For \(r>0\), an accepted offspring must have more trailing zeros than its parent. The two individuals are therefore incomparable, and the total weight increases by \(w_Y\). This is precisely the situation that motivated the denominator in the weight function. We now derive an upper bound on the weight ratio that depends on \(r\).

Since \(X\) is not Pareto optimal, we have \(S_X=a+1+D_X\). Whether or not \(Y\) is Pareto optimal, we have \(S_Y\leq a-r+1+D_Y\). Consequently,
\[
 D_Y\geq D_X+r-(S_X-S_Y).
\]
If the offspring loses \(r\) leading ones but \(S_X-S_Y\) is small, the contribution of the hidden bits must increase accordingly. Using \(S_X\geq S_Y\) and \(D_Y\geq0\), we obtain
\[
 \begin{aligned}
  \frac{d+D_X+r}{d+D_Y}
  &\leq1+\frac{S_X-S_Y}{d+D_Y}\\
  &\leq e^{(S_X-S_Y)/d}.
 \end{aligned}
\]
Substituting this estimate into the weight ratio gives
\[
 \begin{aligned}
  \frac{w_Y}{w_X}
  &=\frac{d+D_X}{d+D_Y}
  e^{-\eta(S_X-S_Y)}\\
  &\leq
  \frac{d+D_X}{d+D_X+r}
  e^{-(\eta-1/d)(S_X-S_Y)}.
 \end{aligned}
\]

First let \(1\leq r\leq a\). Since \(S_X\geq S_Y\) and \(\eta>1/d\) for sufficiently large \(n\), we obtain
\[
 \frac{w_Y}{w_X}
 \leq\frac{d+D_X}{d+D_X+r}.
\]
To obtain exactly \(a-r\) leading ones, the one at position \(a-r+1\) must flip. To increase the number of trailing zeros, the last one at position \(c\) must also flip. Since these two positions are distinct and their bits are flipped independently, the probability of obtaining such an offspring is at most \(1/n^2\) for each \(r\). The parent is retained, and the relative increase in total weight is \(w_Y/w_X\). Summing over \(r\), we bound the contribution of these mutations to \(G\) by
\[
 \begin{aligned}
  n\sum_{r=1}^a\frac1{n^2}
  \frac{d+D_X}{d+D_X+r}
  &\leq
  \frac{d+D_X}{n}
  \int_0^a\frac{\mathrm dx}{d+D_X+x}\\
  &=\frac{d+D_X}{n}
  \ln\left(1+\frac{a}{d+D_X}\right)\\
  &\leq\frac{12(d+D_X)}n,
 \end{aligned}
\]
where the last inequality follows from \(a\leq n\), \(D_X\geq0\), and \(\ln(1+n/d)\to\ln(64001)<12\).

Now let \(r=0\). Every accepted offspring then replaces its parent. An offspring is accepted and has exactly \(a\) leading ones if and only if none of the first \(a+1\) bits and none of the \(n-c\) trailing zeros flips. The probability of this event is
\[
 \left(1-\frac1n\right)^{a+1+n-c}
 \geq\left(1-\frac1n\right)^{n-1}
 \geq e^{-1},
\]
where we used \(c\geq a+2\).

Since \(a_Y=a\) and \(c_Y\leq c\), every hidden position of \(Y\) is also hidden in \(X\). By Lemma~\ref{lem:product-law}, each such position contributes \((1-2/n)b_j\) to \(D_Y\). Recalling that \(S_X=\mathrm{LO}(X)+1+D_X\) and \(S_Y\leq\mathrm{LO}(X)+1+D_Y\), we obtain
\[
 D_Y\leq\left(1-\frac2n\right)D_X,
 \qquad
 S_X-S_Y\geq D_X-D_Y\geq\frac{2D_X}{n}.
\]
Setting \(r=0\) in our bound on the weight ratio gives
\[
 \begin{aligned}
  \frac{w_Y}{w_X}
  &\leq e^{-(\eta-1/d)(S_X-S_Y)}\\
  &\leq e^{-2(\eta-1/d)D_X/n}\\
  &\leq1-\left(\eta-\frac1d\right)\frac{D_X}{n}.
 \end{aligned}
\]
For the last inequality, we use \(0\leq(\eta-1/d)D_X/n\leq\eta\) and \(e^{-2x}\leq1/(1+2x)\leq1-x\) for \(0\leq x\leq1/2\).

Since the offspring replaces its parent, the relative change in total weight is \(w_Y/w_X-1\). Our upper bound on this change is nonpositive. We therefore use the lower bound \(1/e\) on the probability of such a replacement to bound its contribution to \(G\) from above by
\[
 -n\cdot\frac1e
 \left(\eta-\frac1d\right)\frac{D_X}{n}
 =-\frac{\eta-1/d}{e}D_X.
\]

Adding the bounds on the contributions to \(G\) from mutations increasing, decreasing, and preserving the number of leading ones, we obtain
\[
 \begin{aligned}
  G\leq{}&
  e^{-a/n}\left(
  \frac1{19}+1.08\frac{n-c}{n}
  \right)+\frac{12d}{n}\\
  &+\left(
  \frac{1.08}{d}+\frac{12}{n}
  -\frac{\eta-1/d}{e}
  \right)D_X.
 \end{aligned}
\]
The coefficient of \(D_X\) tends to \(-\eta/e<-1/160\) as \(n\) grows. Hence, for all sufficiently large \(n\),
\begin{equation}\label{eq:weight-drift}
 \begin{aligned}
  G&\leq
  e^{-a/n}\left(
  \frac1{19}+1.08\frac{n-c}{n}
  \right)+\frac{12d}{n}-\frac{D_X}{160}\\
  &\leq\frac32-\frac{D_X}{160}.
 \end{aligned}
\end{equation}
The second inequality follows from \(e^{-a/n}\leq1\), \((n-c)/n\leq1\), and \(d/n\leq1/64000\). This proves the first bound for non-Pareto-optimal parents.

\medskip
\noindent
\textbf{The stronger bound for individuals of large weight.} For the second bound, we show that \(G\leq1/50\). Equation~\eqref{eq:weight-drift} gives us two ways to prove this. If \(D_X\) is large, the negative term \(-D_X/160\) offsets the positive term \(3/2\). If both \(a\) and \(c\) are close to \(n\), the positive contributions in the first line are already small. We show that \(w_X\geq e^{-3d/2}\) ensures that at least one of these conditions holds.

By the definition of the weight and \(D_X\geq0\), we have
\[
 -\frac32d\leq\ln w_X
 \leq\eta(S_X-n+d).
\]
Substituting \(\eta=1/40\) gives \(S_X\geq n-61d\). Recall that \(S_X=\mathrm{LO}(X)+1+D_X\).

For \(\mathrm{LO}(X)<n-64d\), we have \(\mathrm{LO}(X)+1\leq n-64d\) and hence \(D_X\geq3d\). In this case,~\eqref{eq:weight-drift} gives \(G\leq3/2-3d/160\leq0\) for all sufficiently large \(n\).

For \(\mathrm{LO}(X)\geq n-64d\), we have \(c\geq a\geq0.999n\), since \(64d\leq n/1000\). Substituting these bounds and \(d/n\leq1/64000\) into the first line of~\eqref{eq:weight-drift} gives \(G\leq1/50\). This proves the second bound.

\medskip
\noindent
\textbf{Pareto-optimal parents.} It remains to consider a Pareto-optimal parent \(X=1^a0^{n-a}\). In this case, \(a=c\) and \(D_X=0\), and the first bound of the lemma reduces to \(G\leq3/2\). An offspring with the same objective values as the parent is identical to it and leaves the weight unchanged. Every other accepted offspring improves one objective at the expense of the other and is retained together with the parent.

For an increase in the number of leading ones,~\eqref{eq:revealing-ones} still applies. Setting \(D_X=0\) and averaging over \(c_Y\) gives an upper bound of \(e^\eta C<1.08\) on the conditional expectation of the weight ratio. For an increase in the number of trailing zeros, we have \(c_Y<c\). Since all bits following position \(c_Y\) are zeros, we obtain \(S_Y\leq c_Y<c=S_X\). Together with \(D_X=0\leq D_Y\), this gives \(w_Y/w_X\leq1\).

Increasing either objective requires preserving the corresponding leading ones or trailing zeros and flipping the corresponding critical bit. The probabilities of increasing the two objectives are therefore at most \((1-1/n)^a/n\) and \((1-1/n)^{n-a}/n\), respectively. Using \(1.08\) as an upper bound on the conditional expectation of the weight ratio in each case gives
\[
 \begin{aligned}
  G
  &\leq1.08\left(
  \left(1-\frac1n\right)^a
  +\left(1-\frac1n\right)^{n-a}
  \right)\\
  &\leq1.08\left(
  1+\left(1-\frac1n\right)^n
  \right)\\
  &\leq1.08(1+e^{-1})<\frac32.
 \end{aligned}
\]
For the second inequality, we used \(x+y\leq1+xy\), which follows from \((1-x)(1-y)\geq0\) for \(x,y\in[0,1]\). Substituting the bounds on \(G\) into \(\mathbb E[W]=(1+\delta G)w_X\) proves both statements of the lemma.
\end{proof}

\subsubsection{Comparing Progress towards the Pareto Front and~towards~\texorpdfstring{$1^n$}{1\textasciicircum n}}
\label{sec:minimum-distance}

Lemma~\ref{lem:arrival} gives an upper bound on the time to reach the Pareto front once the delayed GSEMO has found a solution with at least \(n-d\) leading ones. Combining this result with the bounds on the expected total weight in Lemma~\ref{lem:weight-growth}, we show that, with high probability, the algorithm still requires \(\Omega(n^3)\) steps to find \(1^n\) after first reaching the Pareto front.

\begin{lemma}\label{lem:time-to-extreme}
\label{lem:minimum-distance}
Consider the delayed GSEMO optimizing LOTZ. With probability at least \(1-e^{-\Omega(n)}\), the algorithm does not find \(1^n\) until \(\Omega(n^3)\) steps after it first reaches the Pareto front.
\end{lemma}

\begin{proof}
Let \(\rho\) denote the first time the delayed GSEMO reaches the Pareto front. By Lemma~\ref{lem:population-size}, once \(1^n\) is found, it remains in the population. It therefore suffices to show that, for some \(v=\Theta(n^3)\),
\[
 \Pr\bigl(1^n\in\widetilde P_{\rho+v}\bigr)
 \leq e^{-\Omega(n)}.
\]

To bound this probability, we first consider the progress of the entire population towards \(1^n\) before time \(\rho\). A difficulty is that \(\rho\) is a random time. Conditioning on \(\rho=s\) would exclude all mutations producing a Pareto-optimal solution before time \(s\). To preserve the original selection and mutation probabilities, we therefore fix a nonnegative integer \(s\) and bound the joint probability
\[
 \Pr\bigl(\rho=s,\ 1^n\in\widetilde P_{s+v}\bigr).
\]
We sum over the possible values of \(s\) at the end of the proof.

Let \(h=\lfloor(9e/20)dn^2\rfloor\) and \(t_1=\max\{0,s-h\}\). Suppose that \(t_1>0\). Since every offspring replacing an individual weakly dominates it, the maximum \(\mathrm{LO}\) value in the population never decreases. Hence, if an individual with at least \(n-d\) leading ones is present before time \(t_1\), such an individual is also present at time \(t_1-1\).

Fix any history up to time \(t_1-1\) for which \(\widetilde P_{t_1-1}\) contains such an individual \(x\). If the algorithm has already reached the Pareto front, then \(\rho<s\). Otherwise, since \(\mathrm{LO}(x)+\mathrm{TZ}(x)\geq n-d\) and \(2\leq d\leq n\) for sufficiently large \(n\), Lemma~\ref{lem:arrival} with \(k=d\) applies. As \(t_1-1+h=s-1\), the conditional probability of not reaching the Pareto front before time \(s\) is at most \(e^{-\Omega(d)}\). Averaging over all such histories gives
\[
 \Pr\left(
 \rho=s,\ \exists\,0\leq t<t_1,\ \exists\,x\in\widetilde P_t:
 \mathrm{LO}(x)\geq n-d
 \right)
 \leq e^{-\Omega(d)}.
\]
For \(t_1=0\), the event on the left-hand side is empty.

We now estimate the progress of the population towards \(1^n\) before time \(t_1\). Even an individual with fewer than \(n-d\) leading ones might have a large weight due to its hidden bits. However, for any non-Pareto-optimal individual \(X\) with \(\mathrm{LO}(X)<n-d\), we have
\[
 S_X=\mathrm{LO}(X)+1+D_X\leq n-d+D_X
\]
and hence \(\ln w_X\leq\eta D_X\). A large weight therefore implies a large \(D_X\). For \(D_X>240\), the first bound of Lemma~\ref{lem:weight-growth} gives \(\mathbb E[W]<w_X\).

To take advantage of the negative term \(-\delta D_X/160\) in the upper bound on \(\mathbb E[W]/w_X\), we consider the last \(\Theta(1/\delta)\) steps before time \(t_1\), or all preceding steps if fewer have elapsed since initialization. Let \(H=24/\delta\) and \mbox{\(t_0=\max\{0,t_1-H\}\)}.

In the first phase, from \(t_0\) to \(t_1\), we use the contraction of the bias at hidden positions to reduce the expected total weight. In the second phase, from \(t_1\) to \(s\), we exploit the stronger growth bound for non-Pareto-optimal individuals of sufficiently large weight. In the third phase, starting at time \(s\), we use the general growth bound to show that a further \(\Omega(n^3)\) steps are needed to find \(1^n\).

We start a separate comparison process from each individual in \(\widetilde P_{t_0}\). Before each step from time \(t\) to \(t+1\) with \(t<s\), we remove all Pareto-optimal individuals from these processes. If \(t<t_1\), we also remove all individuals with at least \(n-d\) leading ones.

We also consider a modification of the delayed GSEMO in which the entire population is removed permanently as soon as either restriction is violated. We apply this rule from time \(t_0\) onwards.

Since the weight of an individual depends on its record, whereas the weight function \(g\) in Lemma~\ref{lem:one-step} depends only on the solution itself, we apply Lemma~\ref{lem:one-step} with \(g(z)=\mathbf1\{z=y\}\) for each solution \(y\).

Let \(p_t(y)\) denote the probability that the modified process contains \(y\) at time \(t\), and let \(m_t(y)\) denote the expected number of individuals equal to \(y\) in all comparison processes at time \(t\), in each case after the removals described above. We show by induction that \(p_t(y)\leq m_t(y)\) for all \(t\geq t_0\) and all \(y\).

At time \(t_0\), either the modified process has an empty population or its population consists of exactly the individuals in the comparison processes. Hence, \(p_{t_0}(y)\leq m_{t_0}(y)\).

Suppose that the inequality holds at time \(t\). As in Lemma~\ref{lem:one-step}, let \(S_x\) denote the population obtained after one step of Algorithm~\ref{alg:comparison} starting from \(x\). Since an offspring identical to its parent replaces it, \(S_x\) contains at most one individual equal to \(y\).

If \(y\) satisfies either condition for removal at time \(t+1\), we have \(p_{t+1}(y)=m_{t+1}(y)=0\). Otherwise, by Lemma~\ref{lem:one-step} and the induction hypothesis,
\[
 \begin{aligned}
  p_{t+1}(y)
  &\leq\sum_{x\in\{0,1\}^n}
  p_t(x)\Pr(y\in S_x)\\
  &\leq\sum_{x\in\{0,1\}^n}
  m_t(x)\Pr(y\in S_x)\\
  &=m_{t+1}(y).
 \end{aligned}
\]
The equality follows from the linearity of expectation, since each individual equal to \(x\) in the comparison processes contributes an individual equal to \(y\) with probability \(\Pr(y\in S_x)\). This completes the induction.

Let \(Z_t\) and \(m_t=\sum_y m_t(y)\) denote the expected total weight and the expected number of individuals in the comparison processes at time \(t\), respectively. Let \(R=\eta d\). Since every individual equal to \(1^n\) has weight \(e^R\) regardless of its record, we obtain
\[
 p_{s+v}(1^n)
 \leq m_{s+v}(1^n)
 \leq e^{-R}Z_{s+v}.
\]

On the event \(\rho=s\), the modified process agrees with the delayed GSEMO unless the latter finds a solution with at least \(n-d\) leading ones before time \(t_1\). Together with our earlier application of Lemma~\ref{lem:arrival}, this gives
\begin{equation}\label{eq:probability-extreme}
 \begin{aligned}
  \Pr\bigl(\rho=s,\ 1^n\in\widetilde P_{s+v}\bigr)
  &\leq e^{-\Omega(d)}+p_{s+v}(1^n)\\
  &\leq e^{-\Omega(d)}+e^{-R}Z_{s+v}.
 \end{aligned}
\end{equation}
Since \(R=\Theta(n)\), it suffices to show that \(Z_{s+v}\leq e^{(1-\varepsilon)R}\) for some constant \(\varepsilon>0\) independent of \(s\).

To estimate \(Z_t\), we also require an upper bound on the expected number of individuals in the comparison processes. For \(t<s\), all individuals are non-Pareto-optimal. The population size increases only when an offspring is incomparable with its parent.

Given that a parent is selected, first determine which of its leading ones and trailing zeros flip. This determines which of the two objective values decrease. For the offspring to be incomparable with its parent, exactly one objective value must decrease and the other must increase. Increasing the latter requires flipping the corresponding critical bit. Since the parent is not Pareto optimal, neither critical bit is among its leading ones or trailing zeros. The probability of flipping the corresponding critical bit is therefore still \(1/n\).

Consequently, the probability of generating an incomparable offspring conditional on selecting the parent is at most \(1/n\). Since each individual is selected with probability \(1/(n+1)\), we have \(m_{t+1}\leq(1+\delta)m_t\). By Lemma~\ref{lem:population-size}, \(m_{t_0}\leq n+1\). Hence, for \(t_0\leq t\leq s\),
\[
 m_t\leq(n+1)(1+\delta)^{t-t_0}
 \leq(n+1)e^{(t-t_0)\delta}.
\]

Recall from Section~\ref{sec:lines-of-descent} that each individual in a comparison process has a unique record. Whether an individual is removed at a given time depends only on its objective values, which are determined by its record. Hence, Lemma~\ref{lem:product-law} still applies conditional on this record alone.

Let \(\ell\) denote a possible record at time \(t\), including the initial individual, and let \(w_\ell\) denote the weight of the corresponding individual. Since each record identifies at most one individual, we have
\[
 m_t=\sum_\ell\Pr(\ell),
 \qquad
 Z_t=\sum_\ell\Pr(\ell)w_\ell.
\]
To bound \(Z_{t+1}\), we apply Lemma~\ref{lem:weight-growth} conditional on each record \(\ell\), multiply the resulting bound by \(\Pr(\ell)\), and sum over all records. Removing individuals at time \(t+1\) only decreases the total weight.

\medskip
\noindent
\textbf{Phase 1. Reducing the expected total weight (\(t_0\leq t<t_1\)).} Recall that all individuals have fewer than \(n-d\) leading ones and hence \(\ln w_X\leq\eta D_X\). Since \(\eta=1/40\), we have \(D_X/160\geq(\ln w_X)/4\). The first bound of Lemma~\ref{lem:weight-growth} gives
\[
 \begin{aligned}
  \mathbb E[W]
  &\leq\left(1+\frac{3\delta}{2}
  -\frac{\delta}{4}\ln w_X\right)w_X\\
  &\leq e^{3\delta/2}w_X^{1-\delta/4}.
 \end{aligned}
\]

Let \(M=(n+1)e^{24}\). Since \(t_1-t_0\leq H=24/\delta\), we have \(m_t\leq M\) throughout this phase. Using the concavity of \(x\mapsto x^{1-\delta/4}\), we apply Jensen's inequality with weights \(\Pr(\ell)/M\) for the values \(w_\ell\) and the remaining weight \(1-m_t/M\) for the value zero. We obtain
\[
 \begin{aligned}
  \frac{Z_{t+1}}M
  &\leq e^{3\delta/2}
  \sum_\ell\frac{\Pr(\ell)}M
  w_\ell^{1-\delta/4}\\
  &\leq e^{3\delta/2}
  \left(\sum_\ell\frac{\Pr(\ell)}M
  w_\ell\right)^{1-\delta/4}\\
  &=e^{3\delta/2}
  \left(\frac{Z_t}M\right)^{1-\delta/4}.
 \end{aligned}
\]

Iterating this inequality yields
\[
 \begin{aligned}
  \frac{Z_{t_1}}M
  &\leq\exp\left(
  \frac{3\delta}{2}
  \sum_{i=0}^{t_1-t_0-1}(1-\delta/4)^i
  \right)
  \left(\frac{Z_{t_0}}M\right)^{(1-\delta/4)^{t_1-t_0}}\\
  &\leq e^6
  \left(\frac{Z_{t_0}}M\right)^{(1-\delta/4)^{t_1-t_0}},
 \end{aligned}
\]
where the geometric sum is at most \(4/\delta\).

For \(t_0>0\), we have \(t_1-t_0=H\). Since the weight of each individual is at most \(e^R\), we have \(Z_{t_0}\leq(n+1)e^R\). Moreover,
\[
 (1-\delta/4)^H
 \leq e^{-\delta H/4}
 =e^{-6}<1/400.
\]
Consequently, \(Z_{t_1}/M\leq e^{6+R/400}\).

For \(t_0=0\), we use the fact that the initial solution is chosen uniformly at random. We denote the number of ones in a solution \(x\) by \(|x|_1\). Conditional on the initial solution \(X\), all its bits are known and hence \(S_X=|X|_1\). Averaging over the initial solution and using the independence of its bits gives
\[
 \begin{aligned}
  Z_0
  &\leq e^R\mathbb E\left[
  e^{-\eta(n-|X|_1)}
  \right]\\
  &=e^R\left(\frac{1+e^{-\eta}}2\right)^n\\
  &\leq\exp\left(
  R-\frac{1-e^{-\eta}}2n
  \right)\leq1,
 \end{aligned}
\]
where the last inequality follows from \(R/n\leq\eta/64000\). Hence, \(Z_{t_1}/M\leq e^6\).

In either case,
\[
 Z_{t_1}\leq(n+1)e^{30+R/400}.
\]

\medskip
\noindent
\textbf{Phase 2. Bounding the growth before reaching the Pareto front (\(t_1\leq t<s\)).} We now compare the time bound of Lemma~\ref{lem:arrival} with the bound on the growth of the expected total weight in Lemma~\ref{lem:weight-growth}. The number of leading ones is no longer restricted. However, since no individual is Pareto optimal, the second bound of Lemma~\ref{lem:weight-growth} applies to all individuals of weight at least \(e^{-3d/2}\).

For the remaining individuals, we use our upper bound on the expected population size. Since \(t-t_0\leq H+h\), we have
\[
 m_t\leq(n+1)e^{24+h\delta}
 \leq e^{3d/2},
\]
where the last inequality follows from \(h\delta\leq(9e/20)d\), \(9e/20<3/2\), and \(d=\Theta(n)\). The expected total weight of all individuals of weight less than \(e^{-3d/2}\) is therefore at most \(m_te^{-3d/2}\leq1\).

Applying the first bound of Lemma~\ref{lem:weight-growth} to these individuals and the second bound to all other individuals gives
\[
 Z_{t+1}
 \leq\left(1+\frac{\delta}{50}\right)Z_t
 +\frac{3\delta}{2}.
\]
Since \(75\delta/50=3\delta/2\), adding \(75\) to both sides and iterating gives
\[
 \begin{aligned}
  Z_s+75
  &\leq(1+\delta/50)^{s-t_1}
  (Z_{t_1}+75)\\
  &\leq e^{h\delta/50}(Z_{t_1}+75)\\
  &\leq e^{(9e/25)R}(Z_{t_1}+75),
 \end{aligned}
\]
where we used \(s-t_1\leq h\) and \(h\delta/50\leq(9e/1000)d=(9e/25)R\).

Together with the bound from Phase 1, we obtain
\[
 \begin{aligned}
  Z_s
  &\leq e^{(9e/25)R}
  \bigl((n+1)e^{30+R/400}+75\bigr)\\
  &\leq\bigl((n+1)e^{30}+75\bigr)
  e^{(1/400+9e/25)R}.
 \end{aligned}
\]
Since \(1/400+9e/25<0.982\), the expected total weight at time \(s\) is still exponentially smaller than the weight \(e^R\) of \(1^n\).

\medskip
\noindent
\textbf{Phase 3. Bounding the growth after reaching the Pareto front (\(s\leq t<s+v\)).} From time \(s\) onwards, we allow Pareto-optimal individuals in the comparison processes. Applying the first bound of Lemma~\ref{lem:weight-growth} to all individuals gives \(Z_{t+1}\leq(1+3\delta/2)Z_t\). Hence,
\[
 Z_{s+v}
 \leq(1+3\delta/2)^vZ_s
 \leq e^{3v\delta/2}Z_s.
\]
We choose
\[
 v=\left\lfloor\frac{R}{300\delta}\right\rfloor
 =\Theta(n^3)
\]
to ensure that \(3v\delta/2\leq R/200\). Combining the estimates for the three phases, we obtain
\[
 Z_{s+v}
 \leq\bigl((n+1)e^{30}+75\bigr)
 \exp\left(
 \left(\frac1{400}+\frac{9e}{25}+\frac1{200}\right)R
 \right).
\]

Since \(1/400+9e/25+1/200<0.987\) and \(R=\Theta(n)\), substituting this bound into~\eqref{eq:probability-extreme} yields
\[
 \begin{aligned}
  &\Pr\bigl(\rho=s,\ 1^n\in\widetilde P_{s+v}\bigr)\\
  &\quad\leq e^{-\Omega(d)}
  +\bigl((n+1)e^{30}+75\bigr)e^{-0.013R}\\
  &\quad\leq e^{-\Omega(n)}\qquad\text{uniformly in \(s\).}
 \end{aligned}
\]

We finally sum over the possible values of \(s\). By Lemma~\ref{lem:arrival} with \(k=n\), we have \(\Pr(\rho>(9e/20)n^3)\leq e^{-\Omega(n)}\). A union bound over the remaining \(O(n^3)\) possible values of \(s\) gives
\[
 \begin{aligned}
  \Pr\bigl(1^n\in\widetilde P_{\rho+v}\bigr)
  &\leq\Pr\left(\rho>\frac{9e}{20}n^3\right)\\
  &\quad+
  \sum_{s=0}^{\lfloor(9e/20)n^3\rfloor}
  \Pr\bigl(\rho=s,\ 1^n\in\widetilde P_{s+v}\bigr)\\
  &\leq e^{-\Omega(n)}
  +O(n^3)e^{-\Omega(n)}\\
  &=e^{-\Omega(n)}.
 \end{aligned}
\]
The result follows from \(v=\Theta(n^3)\).
\end{proof}

\subsection{Proof of Theorem~\ref{thm:runtime}}
\label{sec:proof-runtime}

\begin{proof}
Let \(\rho\) denote the first time the delayed GSEMO reaches the Pareto front. By Lemma~\ref{lem:minimum-distance}, there exists a deterministic \(m=\Theta(n^3)\) such that, with probability at least \(1-e^{-\Omega(n)}\), the algorithm does not find \(1^n\) by time \(\rho+m\). By symmetry, the same holds for \(0^n\).

It remains to show that, with probability at least \(1-e^{-\Omega(n)}\), the \(m\) steps following time \(\rho\) correspond to \(\Omega(n^3)\) fitness evaluations of the original~GSEMO.

Consider the first \(\lfloor m/2\rfloor\) of these steps. As long as the Pareto front is not fully covered, there is a Pareto-optimal solution in the population that differs in exactly one bit from a Pareto-optimal solution missing from the population. The probability of selecting such an individual and flipping only the corresponding bit is at least
\[
 \frac{1}{n+1}\frac{1}{n}
 \left(1-\frac1n\right)^{n-1}
 \geq \frac{1}{en(n+1)}.
\]

By Lemma~\ref{lem:population-size}, the number of Pareto-optimal solutions in the population never decreases. Since the above probability bound holds in every step until full coverage, for any constant \(c\in(0,1)\), the probability that the population contains fewer than \(c(n+1)\) Pareto-optimal solutions at time \(\rho+\lfloor m/2\rfloor\) is~at~most
\[
 \Pr\left(
 \operatorname{Bin}\left(
 \left\lfloor\frac m2\right\rfloor,
 \frac{1}{en(n+1)}
 \right)<c(n+1)
 \right).
\]

Since the expectation of this binomial random variable is \(\frac{\lfloor m/2\rfloor}{en(n+1)}=\Theta(n)\), we choose \(c>0\) sufficiently small that \(c(n+1)\) is at most half this expectation. A Chernoff bound thus shows that, with probability at least \(1-e^{-\Omega(n)}\), the population contains at least \(c(n+1)\) Pareto-optimal solutions at time \(\rho+\lfloor m/2\rfloor\).

In this case, the population size remains at least \(c(n+1)\) throughout the remaining \(\lceil m/2\rceil\) steps. Hence, the probability of selecting a non-dummy individual in each of these steps is \(|P|/(n+1)\geq c\). The number of fitness evaluations during these steps therefore stochastically dominates a binomial random variable with parameters \(\lceil m/2\rceil\) and \(c\). Since its expectation is \(c\lceil m/2\rceil=\Theta(n^3)\), another Chernoff bound shows that the probability of fewer than \(cm/4\) fitness evaluations is at most \(e^{-\Omega(n^3)}\).

\samepage
Combining these estimates via a union bound, we conclude that, with probability at least \(1-e^{-\Omega(n)}\), the population of the delayed GSEMO covers a constant fraction of the Pareto front by time \(\rho+\lfloor m/2\rfloor\), and a further \(\Omega(n^3)\) fitness evaluations are needed to find either extreme solution. Omitting the idle steps yields the original GSEMO and preserves the sequence of fitness evaluations. This proves the claimed lower bound with high probability and hence also in expectation.
\end{proof}

Giel~\cite{Giel2003Report} proved an \(O(n^3)\) upper bound both in expectation and with probability at least \(1-e^{-\Omega(n)}\) for a variant of the GSEMO that rejects offspring whose objective values are already represented in the population. For Algorithm~\ref{alg:gsemo}, Bian, Qian, and Tang~\cite{BianQianTang2018} proved the same upper bound in expectation. We briefly show how their argument also yields the high-probability bound.

Their potential is the sum of \(\max_{x\in P}(\LO(x)+\TZ(x))\) and the number of Pareto-optimal solutions in \(P\). It never decreases and takes integer values between \(0\) and \(2n+1\). Given any history before full coverage, the potential increases in the next iteration with probability at least \(1/(en^2)\). We count each such increase and each iteration after full coverage as a success. The number of successes in \(N=\lceil 6en^3\rceil\) iterations thus stochastically dominates a binomial random variable with parameters \(N\) and \(1/(en^2)\). Since the binomial mean is at least \(6n\) and \(2n+1\) increases suffice for full coverage, a Chernoff bound shows that the GSEMO covers the entire Pareto front within \(N+1\) fitness evaluations with probability at least \(1-e^{-\Omega(n)}\).

\section{Conclusion}\label{sec:conclusion}

In this work, we have shown that, with high probability, the GSEMO needs \(\Omega(n^3)\) fitness evaluations to cover the Pareto front of LOTZ. The resulting lower bound on the expected runtime matches the upper bound established more than two decades ago.

With high probability, the GSEMO covers a constant fraction of the Pareto front and still requires \(\Omega(n^3)\) further fitness evaluations to find the first of the two extreme solutions.

Our analysis leaves open how much of the expected runtime is spent after the GSEMO finds the first of the two extreme solutions. In particular, it would be interesting to determine whether \(o(n^3)\) additional fitness evaluations suffice in expectation to cover the entire Pareto front.

\clearpage
\begingroup
\small
\raggedright

\endgroup
\end{document}